%% file: main.tex
\documentclass[conference]{IEEEtran}
\usepackage{times}
\usepackage{amsmath,amssymb}
\usepackage{graphicx}

\usepackage[numbers]{natbib}
\usepackage{multicol}
\usepackage[bookmarks=true]{hyperref}
\hypersetup{
  pdftitle={Keep the Geometry, Update the Certificate: Recoverable Free-Space Mapping under Relative Pose Uncertainty},
  pdfauthor={Lingpeng Chen, Yuchen Zheng, Junfeng Wu},
  pdfsubject={Robotic mapping under relative pose uncertainty},
  pdfkeywords={mapping, relative pose uncertainty, free-space certification}
}

\newtheorem{proposition}{Proposition}
\makeatletter
\def\@opargbegintheorem#1#2#3{%
  \@IEEEtmpitemindent\itemindent\topsep 0pt\trivlist
  \item[\hskip\labelsep{\indent\textbf{#1\ #2}}]%
  \itemindent\@IEEEtmpitemindent\rmfamily (#3).\ }
\makeatother

\begin{document}
\title{Keep the Geometry, Update the Certificate: Recoverable Free-Space Mapping under Relative Pose Uncertainty}
\author{Lingpeng Chen, Yuchen Zheng, Junfeng Wu}
% Add the actual Paper-ID when available.
\maketitle

\begin{abstract}
Odometry drift can shift the apparent positions of previously observed obstacles, 
making occupied space appear free and increasing collision risk.
To maintain a safe map, it is vital to account for robot pose uncertainty.
Existing certifiable mapping methods recursively contract free space using uncertainty in consecutive relative poses. These stepwise contractions may accumulate conservatism for historical observations. We retain source-linked free-space geometry and compute its clearance certificate using the relative-pose uncertainty between the current frame and each historical source, accounting for cross-covariance between their pose estimates. This design may reduce unnecessary contraction and enables re-certification when updated localization permits.
In simulation and on recorded outdoor trajectories, our method certifies more free space than recursive contraction, and, when integrated with a navigation planner, supports safe and efficient exploration by providing more certified space for planning.

% Odometry drift can shift the apparent positions of previously observed obstacles, 
% making occupied space appear free and increasing collision risk.
% To maintain a safe map, it is vital to account for robot pose uncertainty.
% Existing methods recursively contract certified free space at each odometry step 
% using the relative pose covariance between consecutive frames. 
% The method can be overly conservative.
% As these contractions accumulate, even safe passages can appear too narrow for the robot to traverse.
% In this paper, we keep free-space geometry in each observation frame and update its clearance 
% certificate as the relative pose estimate or its uncertainty changes.
% We bound how far relative pose error can shift the obstacles and subtract that margin from the recorded clearance. 
% Accounting for cross-covariance between current and historical pose errors can yield a
% tighter displacement bound.
% When loop closure updates the relative pose and its uncertainty, the
% method recomputes clearance from the retained geometry and can thus
% recover safe space without re-observing the region.
% In simulation and on recorded outdoor trajectories, our method certified more free space than recursive contraction.
% We further integrate our safe map with navigation planner on exploration tasks
% where the additional free space certified by
% our map helps the robot complete its mission safely and efficiently,
% demonstrating the practical value of our method for autonomous navigation.
\end{abstract}

\IEEEpeerreviewmaketitle
% Compact display-math spacing for the current manuscript.
\setlength{\abovedisplayskip}{6pt plus 1pt minus 1pt}
\setlength{\belowdisplayskip}{6pt plus 1pt minus 1pt}
\setlength{\abovedisplayshortskip}{3pt plus 1pt minus 1pt}
\setlength{\belowdisplayshortskip}{3pt plus 1pt minus 1pt}
\input{sections/1_introduction_motivation}
\input{sections/2_related_work}
\input{sections/3_preliminaries_problem}

\input{sections/4_certification}
\input{sections/5_displacement}
\input{sections/6_source_linked_mapping}
\input{sections/7_experiments}

\section{Conclusion and Future Work}
We presented a free-space mapping approach that updates clearance under relative-pose uncertainty while retaining past geometric evidence. Experiments showed more positive-clearance space than CCM and shorter simulated cave exploration time. We are preparing ROV deployment with stereo visual-inertial odometry for underwater exploration.

% Keep references together on their own page as the manuscript develops.
\clearpage
\bibliographystyle{unsrtnat}
\bibliography{references}
\end{document}

%% file: sections/1_introduction_motivation.tex
\section{Introduction}
\label{sec:introduction}

Safe navigation, such as underwater cave exploration
(Fig.~\ref{fig:certification-illustration}, upper right), relies on accurate obstacle clearance.
Odometry drift can misregister historical observations, making occupied space appear free and compromising collision checks
\cite{oleynikova2017voxblox,millane2024nvblox,
florence2018nanomap,agrawal2025certifiably}.
Accounting for pose uncertainty is therefore essential for safety-critical mapping.

Certifiably-Correct Mapping (CCM)
\cite{agrawal2025certifiably} accounts for odometry uncertainty by recursively contracting certified free space as the robot moves. The resulting certificate accumulates a sequence of stepwise contractions. This can be more conservative than directly accounting for the relative-pose uncertainty between the current frame and prior frames, including correlations between their pose estimates \cite{mourikis2006treatment}. Moreover, once free space has been contracted, CCM cannot re-certify it using an improved pose estimate because the original clearance evidence is no longer available in the recursively updated map.

% Certifiably-Correct Mapping (CCM)
% \cite{agrawal2025certifiably} addresses this problem by recursively contracting certified free space according to incremental odometry uncertainty. Although conservative under its assumptions, successive contractions can accumulate even when pose errors are correlated \cite{mourikis2006treatment}, potentially rendering otherwise traversable passages inaccessible. More fundamentally, the recursive update does not preserve the original geometric clearance evidence separately from the contracted certificate. Consequently, localization refinement, such as loop closure, cannot directly recover regions that have lost certification without new observations.

\input{sections/certification_illustration_figure}

These limitations motivate our central question: can previously observed free space be re-certified as localization improves, without re-observing the environment while maintaining probabilistic safety guarantees? Our approach follows a simple principle:
\emph{keep the geometry, update the certificate}. 
As illustrated in Fig.~\ref{fig:certification-illustration}, we retain geometric evidence from past observations as the robot explores and derive a range-dependent displacement bound from the relative-pose uncertainty between the current frame and each observation frame. When localization is refined, we recompute clearance certificates from the retained map evidence, potentially recovering previously uncertified free space without re-observation.

% We evaluate our approach along three dimensions: whether source-based certification reduces unnecessary conservatism compared with recursive contraction under matched safety requirements; whether localization refinement enables free-space recovery without re-observation; and whether the recoverable free space mapping enables safer and more efficient planning.

Our main contributions are:
(1) A \emph{recoverable free-space certification framework} that keeps nominal geometric information and updates the safety margin as localization changes, allowing regions to be re-certified without re-observation;
(2) \emph{Correlation-aware, range-dependent probabilistic displacement bounds} that account for cross-correlations between current and historical pose estimates, as well as nonlinear effects in relative pose transformations;
(3) A \emph{practical safe mapping system}, evaluated in simulation and on real-world trajectories, and demonstrated as a safety-aware mapping layer for downstream navigation.

%% file: sections/certification_illustration_figure.tex
% !TeX root = ../main.tex
\begin{figure}[!t]
 \centering
 \includegraphics[width=\columnwidth]{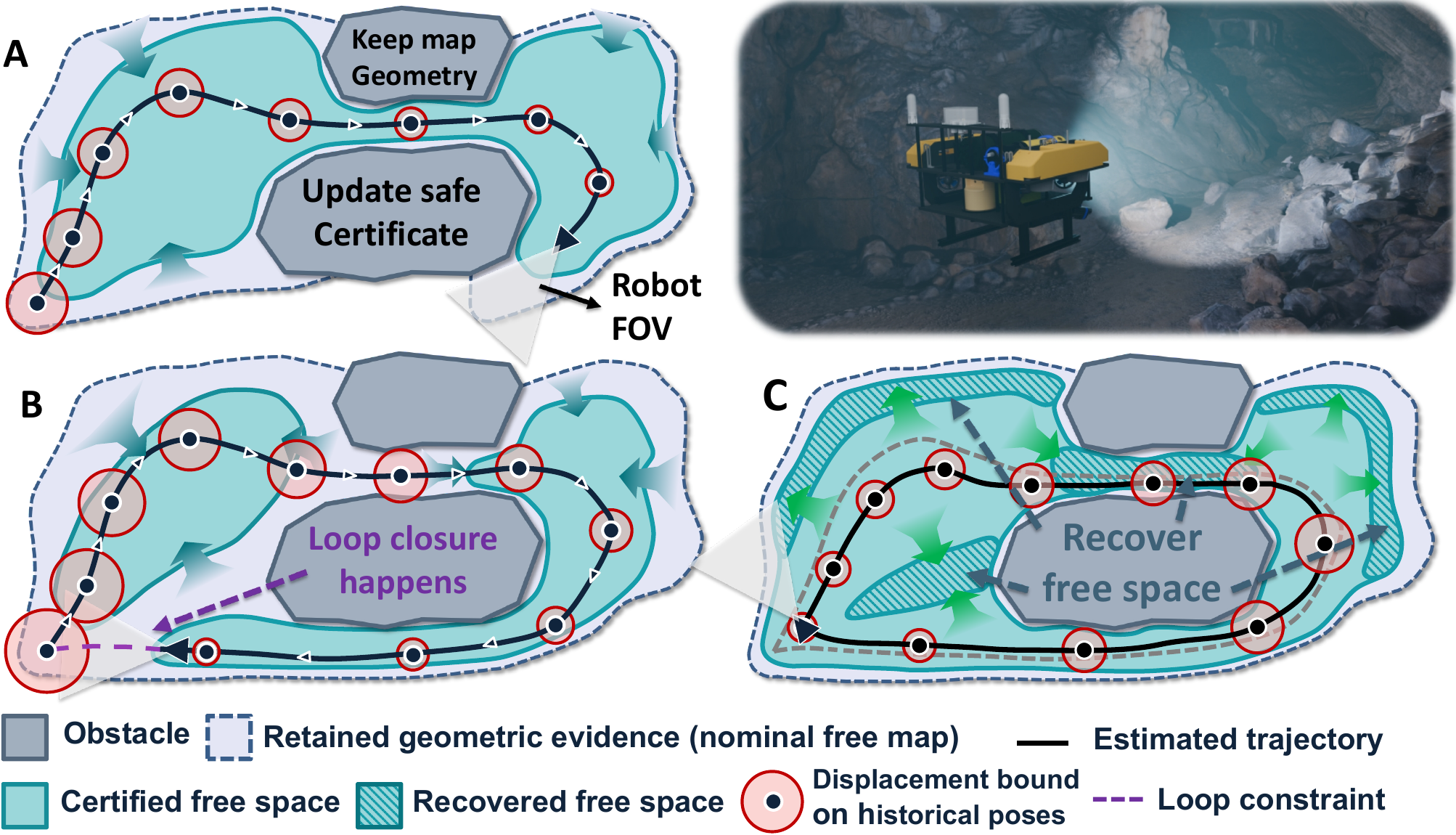}
 \vspace{-15pt}
 \caption{Recoverable free-space certification.
Upper right: an underwater robot exploring a confined cave.
(A) During exploration, geometric evidence is retained while free space is certified under pose uncertainty.
(B) Uncertainty can reduce certified free space; a loop constraint is detected.
(C) After the localization update, certificates are recomputed from the retained evidence, potentially recovering free space (hatched) without re-observation.}

 \label{fig:certification-illustration}
 \label{fig:concept}
 \vspace{-7.5pt}
\end{figure}

%% file: sections/2_related_work.tex
\section{Related Work}
\label{sec:related_work}

\textbf{ESDF mapping and geometric correction.} A Euclidean signed distance field (ESDF) represents the signed distance from each location to the nearest obstacle surface. In free space, its positive distance values provide obstacle clearance for collision checking and trajectory optimization. Voxblox~\cite{oleynikova2017voxblox} and nvblox~\cite{millane2024nvblox} incrementally construct ESDFs from volumetric observations. CCM~\cite{agrawal2025certifiably} further uses an ESDF to represent certified clearance under odometry uncertainty. To correct map geometry after localization updates, Zhang et al.~\cite{zhang2022exploration} select keyframes using a spatially partitioned set-cover procedure and re-integrate observations at updated poses. Our implementation builds on this framework and uses its ESDF to provide nominal clearance for uncertainty-dependent correction.

\textbf{Pose-graph optimization and uncertainty quantification.}
Incremental smoothing methods such as iSAM2~\cite{kaess2012isam2}
refine historical pose estimates as new constraints become available.
To characterize the uncertainty associated with these estimates,
covariance recovery techniques~\cite{kaess2009covariance} provide
access to joint pose covariances, including cross-correlations between
poses. Alternatively, Zeng et al.~\cite{zeng2026polytopic} use
polytopic sets to quantify pose and landmark uncertainty in
landmark-based SLAM. Our framework uses joint pose uncertainty to
characterize the relative pose between the current frame and each
historical source, and recomputes source-linked clearance bounds when
the pose estimates or their uncertainty are updated.

% \textbf{Pose-graph optimization and joint pose uncertainty.} Incremental smoothing methods such as iSAM2~\cite{kaess2012isam2} refine historical pose estimates as new constraints become available. Covariance recovery techniques~\cite{kaess2009covariance} further enable access to joint uncertainty and cross-correlations between estimated poses, which are essential for characterizing relative-pose uncertainty. Related uncertainty-aware mapping approaches include NanoMap~\cite{florence2018nanomap}, which retains historical depth observations for proximity queries, and CCM~\cite{agrawal2025certifiably}, which provides formal free-space guarantees through incremental map contraction. Our framework uses updated pose estimates and their joint uncertainty to derive and recompute source-linked clearance bounds.

%% file: sections/3_preliminaries_problem.tex
\section{Problem Setup and Formulation}
\label{sec:problem}

\subsection{Relative Poses and Uncertainty Model}
Let $G$ denote the global map frame. Let $C_k$ and $C_i$
denote the current robot frame and a historical observation
frame. Transformation
$T_{AB}=(R_{AB},t_{AB})\in SE(3)$ maps points
from frame $B$ to $A$.
Given true poses $T_{GC_j}$ and estimated poses
$\hat T_{GC_j}$, the true and nominal relative
poses from $C_i$ to $C_k$ are
$T_{ki}=T_{GC_k}^{-1}T_{GC_i}, \bar T_{ki}=\hat T_{GC_k}^{-1}\hat T_{GC_i}$ respectively.
For each historical frame $i\in\mathcal I_k$, we use
$\bar T_{ki}$ for nominal registration and characterize the
uncertainty in the true relative pose $T_{ki}$ by a measurable
set $\mathcal U_{ki}\subseteq SE(3)$. This set is derived from
the joint pose uncertainty of frames $C_k$ and $C_i$. We define
the event that the true relative pose lies in this set as
\begin{equation}
    E_{ki}:=\{T_{ki}\in\mathcal U_{ki}\},
    \qquad
    \Pr(E_{ki})\geq 1-\alpha_{ki}.
    \label{eq:pose_event}
\end{equation}
where $\alpha_{ki}\in(0,1)$ is chosen such that the true
relative pose lies in $\mathcal U_{ki}$ with probability at
least $1-\alpha_{ki}$ under the uncertainty model. The event that these bounds hold
simultaneously for all historical frames is $\mathcal E_k:=\bigcap_{i\in\mathcal I_k}E_{ki}$.

\subsection{Observed Free Space and Certification Objective}

For a free-space set $\mathcal F\subseteq\mathbb R^3$, define the
distance field $d:\mathbb R^3\to\mathbb R$ by $d(x):=\operatorname{dist}(x,\mathcal F^c)$, where $\mathcal F^c:=\mathbb R^3\setminus\mathcal F$.
The value $d(x)$ is the clearance at $x$.

Let $\mathcal F^G$ denote the true free space in the global frame $G$,
and let $F_i$ denote the free space observed in frame $C_i$.
The true free space expressed in the current frame $C_k$ is
$\mathcal F_k^{\mathrm{true}}:=T_{GC_k}^{-1}\mathcal F^G$.
Assuming valid observations in a static environment, registering the
observations using the true relative poses gives the observed free
space in $C_k$:
$\mathcal F_k^\star
    :=\bigcup_{i\in\mathcal I_k}T_{ki}F_i
    \subseteq\mathcal F_k^{\mathrm{true}}$.
The corresponding true distance field is $\operatorname{dist}(x,(\mathcal F_k^\star)^c)$.

In practice, the true relative poses are unavailable. Registering
the observations using the nominal relative poses $\bar T_{ki}$
instead gives the nominal space 
$\hat{\mathcal F}_k :=\bigcup_{i\in\mathcal I_k}\bar T_{ki}F_i$, with distance field $\operatorname{dist}(x,(\hat{\mathcal F}_k)^c)$.
Relative-pose errors can cause $\operatorname{dist}(x,(\hat{\mathcal F}_k)^c)$ to overestimate the
true clearance $\operatorname{dist}(x,(\mathcal F_k^\star)^c)$, thus producing a potentially unsafe map.

As mapping proceeds, our objective at each time $k$ is to use the
nominal distance field and historical relative-pose
uncertainty to construct a conservative distance field $h_k$
satisfying:
\begin{equation}
    h_k(x)\leq \operatorname{dist}(x,(\mathcal F_k^\star)^c),
    \qquad x\in\mathbb R^3,
    \label{eq:certification_objective}
\end{equation}
on the joint relative-pose event $\mathcal E_k$.
Therefore, a point with positive certified clearance belongs to
the observed free space and hence to the true free space:
$h_k(x)>0 \implies x\in\mathcal F_k^\star
\subseteq\mathcal F_k^{\mathrm{true}}$.

%% file: sections/4_certification.tex
\section{Recoverable Free-Space Certification}
\label{sec:certification}

We retain clearance evidence in each observation frame and subtract a
displacement margin to account for relative-pose error. When localization
changes, we recompute the certificate from the retained evidence. This
section presents the certificate; Sec.~\ref{sec:displacement} derives the
margin, and Sec.~\ref{sec:implementation} describes the mapping implementation.

For a query $x_k$ in the current frame $C_k$, let
$\bar{x}_i=\bar T_{ki}^{-1}x_k$ and $x_i^\star=T_{ki}^{-1}x_k$ be its
nominal and true locations in a historical observation frame $C_i$, respectively.
Let $d_i=\operatorname{dist}(\bar{x}_i,F_i^c)$ denote the clearance at the nominal location.
As shown in Fig.~\ref{fig:clearance}, a lower bound on the
clearance at $x_i^\star$ is obtained by subtracting from $d_i$ a bound $\rho_{ki}(\|\bar{x}_i\|)$
on the displacement $\|x_i^\star-\bar{x}_i\|$ caused by relative-pose error.

\begin{proposition}[Source-based clearance certification]
\label{prop:clearance}
Suppose $\|x_i^\star-\bar{x}_i\|\leq\rho_{ki}(\|\bar{x}_i\|)$. Define the
source-based clearance certificate as
\begin{equation}
    h_{ki}(x_k):=d_i-\rho_{ki}(\|\bar{x}_i\|).
    \label{eq:source_certificate}
\end{equation}
Then the certificate is a lower bound on the clearance with respect to
both source $i$ and the full observed free space:
\begin{equation}
    h_{ki}(x_k)
    \leq \operatorname{dist}\bigl(x_k,(T_{ki}F_i)^c\bigr)
    \leq \operatorname{dist}\bigl(x_k,(\mathcal F_k^\star)^c\bigr).
    \label{eq:source_to_observed_clearance}
\end{equation}
Consequently, $h_{ki}(x_k)>0$ implies $x_k\in\mathcal F_k^\star$.
\end{proposition}

\noindent\textit{Proof.} Since the distance to a set is 1-Lipschitz,
\[
\begin{aligned}
\operatorname{dist}(x_i^\star,F_i^c)
&\geq\operatorname{dist}(\bar{x}_i,F_i^c)
    -\|x_i^\star-\bar{x}_i\|\\
&\geq d_i-\rho_{ki}(\|\bar{x}_i\|)=h_{ki}(x_k).
\end{aligned}
\]
Rigid transformations preserve distances, so
$\operatorname{dist}(x_i^\star,F_i^c)
=\operatorname{dist}\bigl(x_k,(T_{ki}F_i)^c\bigr)$.
Furthermore, $T_{ki}F_i\subseteq\mathcal F_k^\star$, and hence
\[
\operatorname{dist}\bigl(x_k,(T_{ki}F_i)^c\bigr)
\leq\operatorname{dist}\bigl(x_k,(\mathcal F_k^\star)^c\bigr).
\]
The stated inequalities follow.\hfill\IEEEQED\par

Proposition~\ref{prop:clearance} holds whenever the displacement bound is
satisfied. In Sec.~\ref{sec:map_displacement_bounds}, we derive a margin
$\rho_{ki}$ that bounds the displacement for every query on the
relative-pose event $E_{ki}$. Therefore, by Eq.~\ref{eq:pose_event},
under the pose uncertainty model, the source-based clearance bound holds
simultaneously for all queries with probability at least $1-\alpha_{ki}$.

A query point $x_k$ may have valid clearance information from multiple
historical observation frames. Let $\mathcal I_k(x_k)\subseteq\mathcal I_k$
denote the corresponding set of sources. On the joint event
$\mathcal E_k=\bigcap_{i\in\mathcal I_k}E_{ki}$, each source
$i\in\mathcal I_k(x_k)$ provides a lower bound $h_{ki}(x_k)$ on the
clearance in the full observed free space. For a query with
$\mathcal I_k(x_k)\ne\varnothing$, we therefore define
\begin{equation}
    h_k(x_k):=\max_{i\in\mathcal I_k(x_k)}h_{ki}(x_k).
\end{equation}
The resulting distance field remains conservative and satisfies
Eq.~\ref{eq:certification_objective}. Taking the maximum allows us to
retain free space certified by any of the valid sources.

\input{sections/source_clearance_figure}

\noindent\textbf{Recoverability.} When a localization update changes the
estimated relative pose $\bar T_{ki}$ or its uncertainty, we recompute the
clearance certificate in Eq.~\ref{eq:source_certificate} from the retained
source geometry using the updated $\bar T_{ki}$ and displacement margin
$\rho_{ki}$. Reduced pose uncertainty can lower $\rho_{ki}$, allowing
previously uncertified free space to be recovered without
re-observation when the recomputed certificate $h_{ki}(x_k)$ becomes positive.

%% file: sections/source_clearance_figure.tex
\begin{figure}[!t]
 \centering
 \includegraphics[width=\columnwidth]{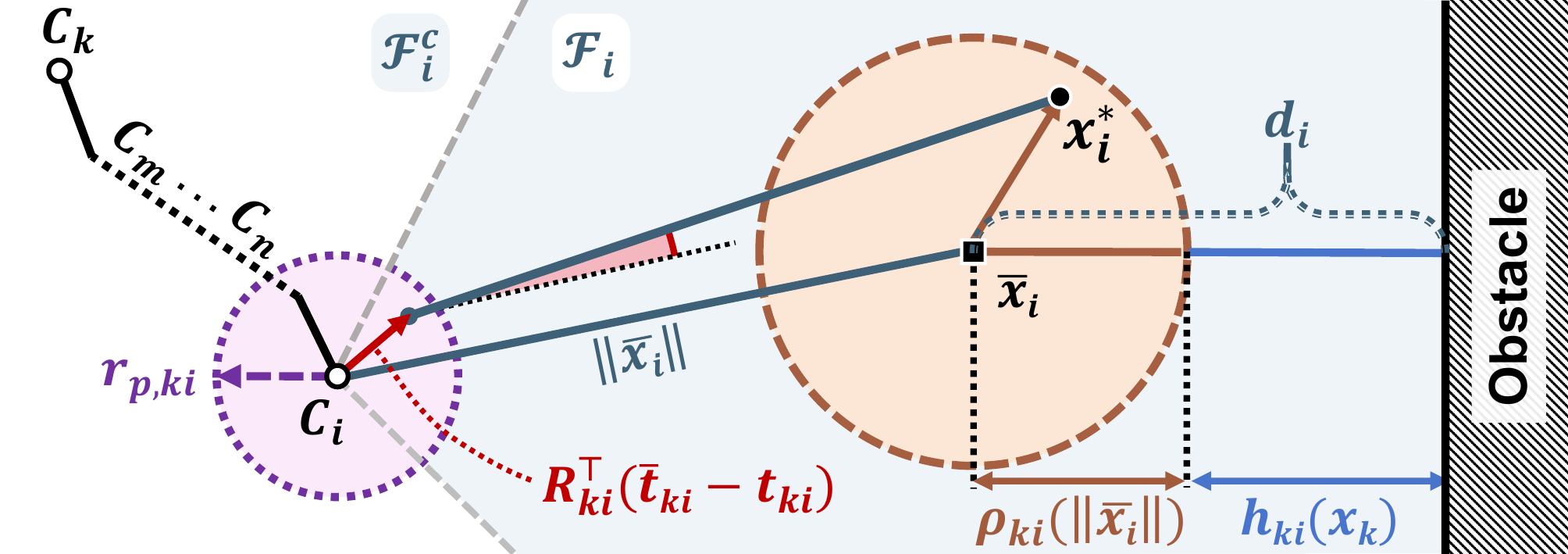}
 \caption{Source-based clearance certification.
The nominal clearance $d_i$ is reduced by the range-dependent
displacement margin $\rho_{ki}(\|\bar{x}_i\|)$, yielding the
clearance certificate $h_{ki}(x_k)$ on the relative-pose event.}

 \label{fig:clearance}
 \vspace{-10pt}
\end{figure}

%% file: sections/5_displacement.tex
% !TeX root = ../main.tex
\section{Pose-Error-Induced Map Displacement Bounds}
\label{sec:displacement}

The clearance certificate in Sec.~\ref{sec:certification} requires
a bound on the displacement between the nominal and true locations
of a query in the historical observation frame. For each current--source
pair $(k,i)$, we derive this margin $\rho_{ki}$ from the joint uncertainty of the current and historical poses. Sec.~V-A characterizes the relative-pose errors. Sec.~V-B bounds these errors
probabilistically and uses them to construct a range-dependent
displacement margin for the certificate.

\subsection{Correlation-Aware Relative Pose Errors}
\label{sec:relative_pose_errors}
For a current--historical pose pair $(k,i)$, let $p_j$ and $R_j$ denote the translation and rotation of $T_{GC_j}$, respectively. Each pose is expressed in its original backend chart as $p_j=p_j^0+\epsilon_j, \quad  R_j=R_j^0\operatorname{Exp}(\vartheta_j), \quad j\in\{k,i\},$ where $p_j^0,R_j^0$ are the reference position and orientation, and $\epsilon_j,\vartheta_j$ are the corresponding translation and rotation errors.

Following pose uncertainty modeling in perturbation coordinates~\cite{barfoot2024state}, we approximate the joint distribution of the current and historical pose perturbations by a Gaussian $\xi=\operatorname{col}(\epsilon_k,\vartheta_k,\epsilon_i,\vartheta_i)\sim\mathcal N(\mu_\xi,P_\xi)$.
The joint covariance $P_\xi$, obtained from the localization backend, includes the cross-covariance between the two poses~\cite{kaess2009covariance}. The probability bounds derived below hold under this model. Their empirical coverage can be assessed and improved by calibrating the backend's uncertainty estimates against reference trajectories~\cite{huang2014consistent}.

The relative translation depends on the position difference $p_i-p_k=d_0+\nu$, where $d_0=p_i^0-p_k^0$ and $\nu=\epsilon_i-\epsilon_k$. Together with the rotation error coordinates, define $z=\operatorname{col}(\nu,\vartheta_k,\vartheta_i)$. Since $z$ is a linear transformation of $\xi$, it follows that $z\sim\mathcal N(\mu,P_z)$. Its mean and covariance follow from $\mu_\xi$ and $P_\xi$ through the linear transformation, accounting for cross-covariance between the two poses.

The relative pose can therefore be expressed as a function of $z$, with translation and rotation given by $t_{ki}(z)=R_k^\top(d_0+\nu), \quad  R_{ki}(z)=R_k^\top R_i$. Evaluating them at the coordinate mean $\mu$ gives the nominal relative pose $\bar t_{ki}=t_{ki}(\mu), \quad  \bar R_{ki}=R_{ki}(\mu).$ We define the nominal rotation of the current frame as $\hat R_k=R_k^0\operatorname{Exp}(\mu_{\vartheta_k})$. For brevity, write $t=t_{ki}(z)$, $R=R_{ki}(z)$, $\bar t=\bar t_{ki}$, and $\bar R=\bar R_{ki}$.

To characterize the relative-pose errors, we apply a first-order Taylor expansion to the relative translation and rotation about $\mu$. Let $\Delta z=z-\mu$. Define $a=\|\Delta\vartheta_k\|, \quad  b=\|\Delta\vartheta_i\|, c=\|\Delta\nu\|, \quad  H=\|d_0+\mu_\nu\|.$ We decompose relative-pose errors into first-order terms and nonlinear remainders:
\begin{equation}
\begin{aligned}
t-\bar t
&=J_{tz}\Delta z+r_t,
&\|r_t\|&\leq \frac12 Ha^2+ac,\\
R-\bar R
&=[J_{wz}\Delta z]_\times\bar R+R_e,
&\|R_e\|_2&\leq \frac12(a+b)^2,
\end{aligned}
\label{eq:nonlinear_remainders}
\end{equation}
where $J_{tz}=[\hat R_k^\top\; [\bar t]_\times D_k\; 0]$ and $J_{wz}=[0\; -D_k\; \bar R D_i]$ are the translation and left-rotation Jacobians evaluated at $\mu$, respectively, with $D_j=J_r(\mu_{\vartheta_j})$ and $J_r$ denoting the right Jacobian of the rotation exponential map. The remainder bounds account for the nonlinear effects beyond the first-order approximation and follow from Taylor's integral remainder along $\mu+\tau\Delta z$, $\tau\in[0,1]$.  In particular, the translation remainder accounts for rotational curvature and rotation--translation coupling, while the rotation remainder bounds the second-order effects of the rotation errors of the two poses. 

\subsection{Map Displacement Bounds from Relative Pose Errors}
\label{sec:map_displacement_bounds}

To bound the relative-pose errors, we first bound the Gaussian first-order terms and the coordinate deviations that govern the nonlinear remainders in Eq.~\ref{eq:nonlinear_remainders}. We then combine these bounds to obtain a displacement margin for historical map points.

\paragraph{Relative-Pose Error Bounds}
Let $e_t=J_{tz}\Delta z$ and $e_w=J_{wz}\Delta z$ denote the first-order translation and left-rotation error vectors. Since $\Delta z\sim\mathcal N(0,P_z)$, they are Gaussian with covariances $\Sigma_m=J_{mz}P_zJ_{mz}^{\top}$, $m\in\{t,w\}$.

To bound these Gaussian errors, consider a centered three-dimensional Gaussian vector $e$ with covariance $\Sigma\succeq0$ and an allowed failure probability $\alpha\in(0,1)$. Define
\begin{equation}
q(\Sigma,\alpha)=
\sqrt{\chi_3^2(1-\alpha)\lambda_{\max}(\Sigma)},
\label{eq:gaussian_norm_bound}
\end{equation}
where $\lambda_{\max}(\Sigma)$ is the maximum variance over all directions, and $\chi_3^2(1-\alpha)$ is the chi-squared quantile with three degrees of freedom. The resulting bound satisfies $\Pr\bigl(\|e\|\leq q(\Sigma,\alpha)\bigr)\geq1-\alpha.$ We apply this bound to the first-order errors $e_t,e_w$ and the coordinate deviations $\Delta\nu,\Delta\vartheta_k,\Delta\vartheta_i$. Define their respective norm bounds as $q_t=q(\Sigma_t,\alpha_1)$, $q_w=q(\Sigma_w,\alpha_1)$, $q_\nu=q(P_z^{\nu\nu},\alpha_2)$, and $q_j=q(P_z^{\vartheta_j\vartheta_j},\alpha_2)$ for $j\in\{k,i\}$,
where $P_z^{\nu\nu}$ and $P_z^{\vartheta_j\vartheta_j}$ are the corresponding covariance blocks of $P_z$.

To ensure that all five bounds hold simultaneously with probability at least $1-\alpha_{ki}$, the union bound requires only $2\alpha_1+3\alpha_2\leq\alpha_{ki}$, without requiring independence among the errors. In our implementation, we choose $\alpha_1=2\alpha_{ki}/5$ and $\alpha_2=\alpha_{ki}/15$, for which $2\alpha_1+3\alpha_2=\alpha_{ki}$. Therefore, with probability at least $1-\alpha_{ki}$, the first-order errors and the coordinate deviations simultaneously satisfy their bounds.

On this joint event, substituting these bounds into Eq.~\ref{eq:nonlinear_remainders} gives:
\begin{equation}
\begin{aligned}
\|t_{ki}-\bar t_{ki}\|
&\leq r_{p,ki}
:=q_t+\tfrac12Hq_k^2+q_kq_\nu,\\
\|R_{ki}-\bar R_{ki}\|_2
&\leq c_{R,ki}
:=q_w+\tfrac12(q_k+q_i)^2.
\end{aligned}
\label{eq:pose_error_bounds}
\end{equation}
The rotation bound uses $\|[e_w]_\times\bar R\|_2=\|e_w\|$. We define $\mathcal U_{ki}$ in Eq.~\ref{eq:pose_event} as the set of relative poses satisfying both bounds in Eq.~\ref{eq:pose_error_bounds}. Thus, the joint event implies $T_{ki}\in\mathcal U_{ki}$, and hence $\Pr(E_{ki})\geq1-\alpha_{ki}$.

\paragraph{Map Displacement Bound}
Given the relative-pose error bounds derived above, we use them to bound the resulting displacement of historical map points, providing the margin required by the clearance certificate in Sec. IV.

\begin{proposition}[Map displacement bound]
\label{prop:displacement}
In the relative-pose event $E_{ki}$, for every query $x_k\in\mathbb R^3$, the displacement between its true location $x_i^\star=T_{ki}^{-1}x_k$ and nominal location $\bar{x}_i=\bar T_{ki}^{-1}x_k$ in $C_i$ satisfies:
\begin{equation}
\begin{aligned}
\|x_i^\star-\bar{x}_i\|
&\leq\rho_{ki}(\|\bar{x}_i\|) = r_{p,ki}+c_{R,ki}\|\bar{x}_i\|,
\end{aligned}
\label{eq:displacement_bound}
\end{equation}
\end{proposition}

\begin{proof}
Since $T_{ki}$ is a rigid transform and $T_{ki}x_i^\star=x_k$, distance invariance gives $\|x_i^\star-\bar{x}_i\|=\|x_k-T_{ki}\bar{x}_i\|$. Substituting $x_k=\bar R_{ki}\bar{x}_i+\bar t_{ki}$ and applying the triangle inequality gives
\[
\|x_i^\star-\bar{x}_i\|\leq\|t_{ki}-\bar t_{ki}\|+\|R_{ki}-\bar R_{ki}\|_2\|\bar{x}_i\|.
\]
On $E_{ki}$, the relative-pose bounds in Eq.~\ref{eq:pose_error_bounds} therefore yield $\|x_i^\star-\bar{x}_i\|\leq r_{p,ki}+c_{R,ki}\|\bar{x}_i\|$. The argument holds for every query $x_k$ on the same event.
\end{proof}

Fig.~\ref{fig:clearance} illustrates how relative-pose error affects
the query location in the historical frame: translation shifts it,
while rotation produces a displacement that grows with its distance
from the source frame $C_i$. Our bounds capture these effects through
$r_{p,ki}$ and $c_{R,ki}$, respectively, yielding the
range-dependent margin $\rho_{ki}$ in Eq.~\ref{eq:displacement_bound}.
On $E_{ki}$, this margin bounds the separation between $\bar{x}_i$ and
$x_i^\star$ and can therefore be subtracted from the retained clearance
to obtain the certificate in Eq.~\ref{eq:source_certificate}.
In Sec.~\ref{sec:implementation}, we use these source-wise margins
to correct the nominal clearance in our mapping system.

%% file: sections/6_source_linked_mapping.tex
\section{Clearance Mapping with Relative-Pose Uncertainty}
\label{sec:implementation}

To apply the source-based certificate in Sec.~\ref{sec:certification}, our mapping system associates each voxel with its latest observation frame and uses the corresponding relative-pose uncertainty to correct its nominal ESDF clearance. The system builds on the volumetric mapping framework of \cite{zhang2022exploration} and uses an iSAM2 localization backend~\cite{kaess2012isam2}. When localization updates revise historical poses, retained observations are re-integrated at the updated poses, and clearance is recomputed using the updated relative-pose uncertainty.

\subsection{Joint Pose Queries and Current-Frame Attachment}

The localization backend updates current and historical pose estimates as odometry and loop-closure constraints are incorporated. For each current–source pair, we require joint pose uncertainty to construct the joint pose error model in Sec.~\ref{sec:relative_pose_errors}. However, querying every pair becomes costly as the number of historical sources grows, and the current frame may not yet be included in the pose graph.

\input{sections/joint_uncertainty_figure}

For efficient queries, we connect the current frame $k$ to a small set of
graph states $S$, as shown in Fig.~\ref{fig:relative_pose}(a). At a fixed
linearization, we cache the covariance blocks $\mathcal C_i=(P_{SS},P_{Si},P_{ii})$
for each source $i$. The attachment model $\mathcal A_k$ relates $k$ to $S$ and accounts for its
remaining uncertainty.\footnote{For a linear attachment
$\delta x_k=A_k\delta x_S+\eta_k$ with residual covariance $Q_k$,
if $\eta_k$ is uncorrelated with the backend states, then
$P_{kk}=A_kP_{SS}A_k^\top+Q_k$ and $P_{ki}=A_kP_{Si}$.
The attachment and cached covariances must use consistent
backend versions and linearization coordinates.}
It combines with the cached blocks to obtain the joint covariance
$P_{\xi,ki}=\Phi(\mathcal C_i,\mathcal A_k)$, thus avoiding a separate covariance
query for each current--source pair. The resulting covariance is then used in
Eq.~\ref{eq:pose_error_bounds} to compute the displacement-bound parameters
$(r_{p,ki},c_{R,ki})$, shared by all voxels associated with source $i$.

\subsection{Observation-Frame-Linked Distance Field}

To apply the source-based certificate in Eq.~\ref{eq:source_certificate},
we adopt a \textbf{latest-observation} strategy: each voxel $v$ is associated with
its latest observation source $i$. We fuse its surface distance with the
latest measurement $D_{vi}$: $ D_v^{\mathrm{new}}=\mathcal U_{\lambda,\mathbf w}
 (D_v^{\mathrm{old}},D_{vi})$.
Here $\mathcal U_{\lambda,\mathbf w}$ is a weighted average in which
$\lambda$ scales the contribution of previous observations.
Eq.~\ref{eq:source_certificate} requires the clearance and displacement
margin to refer to the same observation source. To associate each voxel value
with its latest source, we set $\lambda=0$, discarding its historical surface-distance value
at each update. We then use the resulting ESDF value $d_v^{\mathrm{ESDF}}$
as an approximation to the source clearance $d_i$.
% We later evaluate how historical weighting affects safety in Sec.~\ref{sec:experiments}.

As shown in Fig.~\ref{fig:relative_pose}(b), each voxel stores its source index $i$ and source range $L_v=\|\bar{x}_i\|$. The source index selects the parameters $(r_{p,ki},c_{R,ki})$, and the range determines the displacement margin $\rho_{ki}(L_v)$. 
Finally, we apply
Eq.~\ref{eq:source_certificate} to obtain the corrected clearance estimate
$h_{k,v}=h_{ki,v}=d_v^{\mathrm{ESDF}}-\rho_{ki}(L_v)$,
updated as localization evolves.

% Following Sec.~IV-B, localization updates trigger re-integration of retained
% keyframes and recomputation of the clearance using updated,
% consistent map and pose-uncertainty data.

%% file: sections/joint_uncertainty_figure.tex
% !TeX root = ../main.tex
\begin{figure}[!t]
 \centering
 \includegraphics[width=\columnwidth]{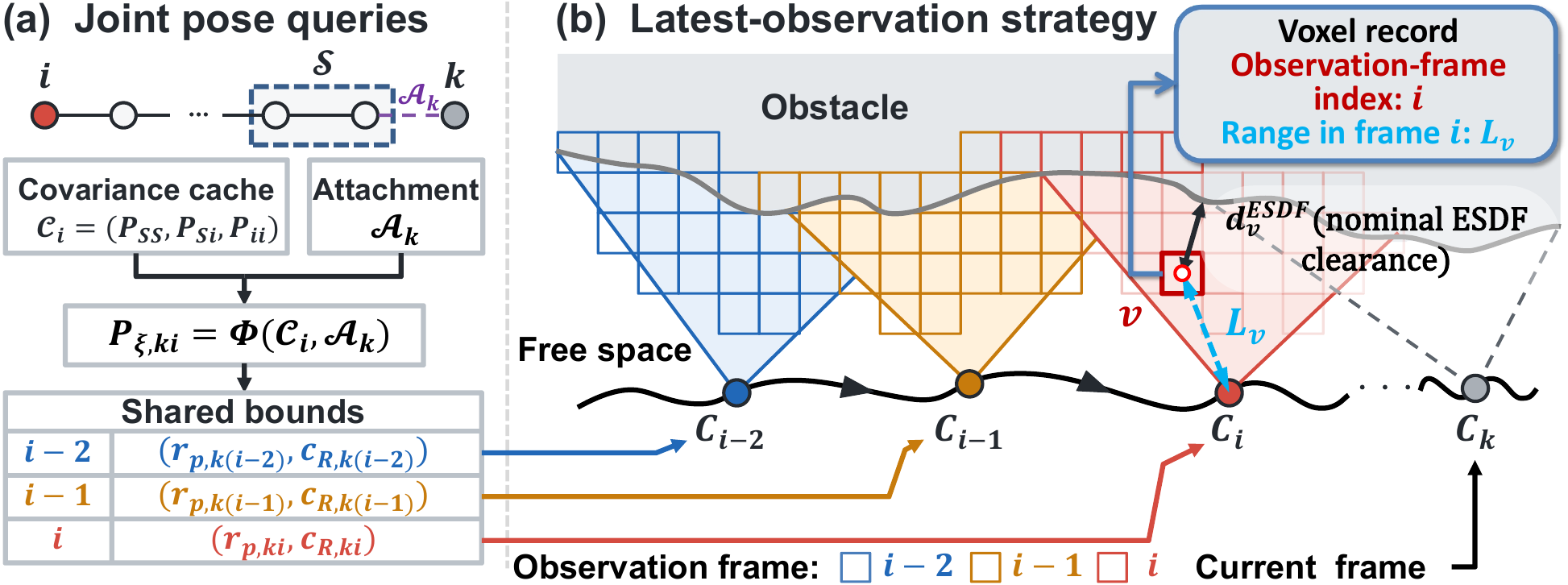}
 \vspace{-15pt}
 \caption{Source-linked clearance update. (a) Cached covariance blocks and the current-frame attachment provide joint uncertainty of the current and historical poses, from which displacement-bound parameters are computed for each source. (b) Each voxel uses its stored source index and range to select the parameters and compute its displacement margin.}
 \label{fig:relative_pose}
 \vspace{-16pt}
\end{figure}

%% file: sections/7_experiments.tex
% !TeX root = ../main.tex
\begin{figure*}[!t]
\centering
\setlength{\abovecaptionskip}{2pt}
\includegraphics[width=\textwidth]{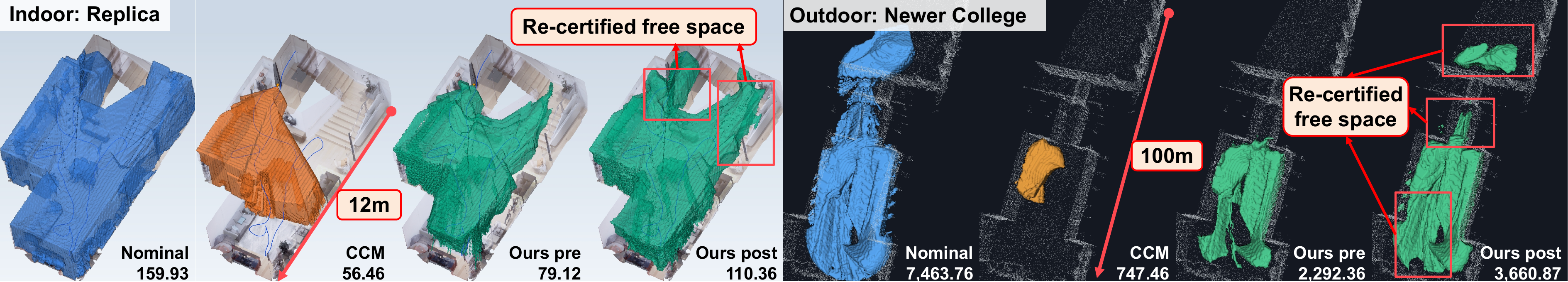}
\caption{Free-space maps in Replica apartment (left) and Newer College \textit{2020} (right). From left to right: nominal, CCM, ours before loop closure, and ours after loop closure. Labels give free-space volumes in m$^3$; red boxes highlight areas re-certified after loop closure.}
\label{fig:replica-maps}
\vspace{-12pt}
\end{figure*}

\section{Experimental Evaluation}
\label{sec:experiments}

We compare our method with a nominal ESDF and CCM's certified
ESDF~\cite{agrawal2025certifiably} to evaluate their effects on
clearance accuracy and navigation. We first assess mapping performance
across simulated Replica scenes~\cite{straub2019replica} and then on
Newer College trajectories~\cite{ramezani2020newer,zhang2021multicamera}
recorded in real-world environments. Finally, we compare the methods in
an underwater cave exploration task to examine their influence on
navigation.
% comparing our method with three mapping approaches: a nominal ESDF, a distance-based forgetting heuristic, and CCM's certified ESDF.

\subsection{Simulation Evaluation on Replica}

We evaluate mapping on 18 Replica scenes, using three for odometry covariance calibration and the remaining 15 for evaluation. Rendered stereo images provide visual odometry and depth is used for mapping. The iSAM2 pose graph~\cite{kaess2012isam2}
combines odometry and verified loop-closure constraints to estimate poses
and joint uncertainty.

\begin{table}[!b]
\vspace{-12pt}
\centering
% Keep the table number and caption in the same paragraph for this table.
\makeatletter
\long\def\@makecaption#1#2{{\footnotesize\textsc{#1.} #2\par}\vspace{4pt}}
\makeatother
\caption{Final-map results averaged across trajectories. Each cell reports free-space volume (m$^3$) / clearance overestimation rate (\%) / 95th-percentile overestimation (m).}
\label{tab:map-results}
\footnotesize
\renewcommand{\arraystretch}{1.25}
\setlength{\tabcolsep}{3pt}
\begin{tabular}{lccc}
\hline
Dataset & Nominal & Ours & CCM \\
\hline
Replica ($n=15$) & 103.2/20.4/0.58 & 59.0/3.6/0.20 & 27.9/3.5/0.16 \\
\hline
Newer College & 12103.6/54.6/2.60 & 2411.2/15.8/0.45 & 688.9/16.9/0.50 \\
\hline
\end{tabular}

\par\raggedright
Replica results are averaged over the 15 held-out trajectories. Voxel sizes are 0.05 m for
Replica and 0.375 m for Newer College.
\end{table}

For each map, we report 1) final free-space volume; 2) the clearance
overestimation rate; and 3) the 95th percentile of clearance
overestimation.
We align each map to the true reference using its current camera pose, compute the metrics for each trajectory, and report their averages in
Table~\ref{tab:map-results}. Across the Replica trajectories, our method
retains more than twice the free-space volume of CCM on average
(59.0 versus 27.9~m$^3$), with comparable clearance overestimation rates
(3.6\% versus 3.5\%) and 95th-percentile overestimation
(0.20 versus 0.16~m). 

Our space advantage arises not only from accounting for correlations in
relative-pose uncertainty, but also from the recoverability enabled by
retaining geometry and updating certificates. In the
10 m-scale apartment5 scene
(Fig.~\ref{fig:replica-maps} left), a loop closure at 72 s increases our free-space volume from 79.12 to 110.36~m$^3$, from 1.40 to 1.95 times that of CCM.

\textbf{Historical fusion.} We also compare latest-observation updates ($\lambda=0$) with standard TSDF fusion
($\lambda>0$). The results suggest that fusion, which can reduce surface
noise~\cite{newcombe2011kinectfusion}, remains practical for our method.

\begin{figure}[!b]
\vspace{-12pt}
\centering
\setlength{\abovecaptionskip}{2pt}
\includegraphics[width=\columnwidth]{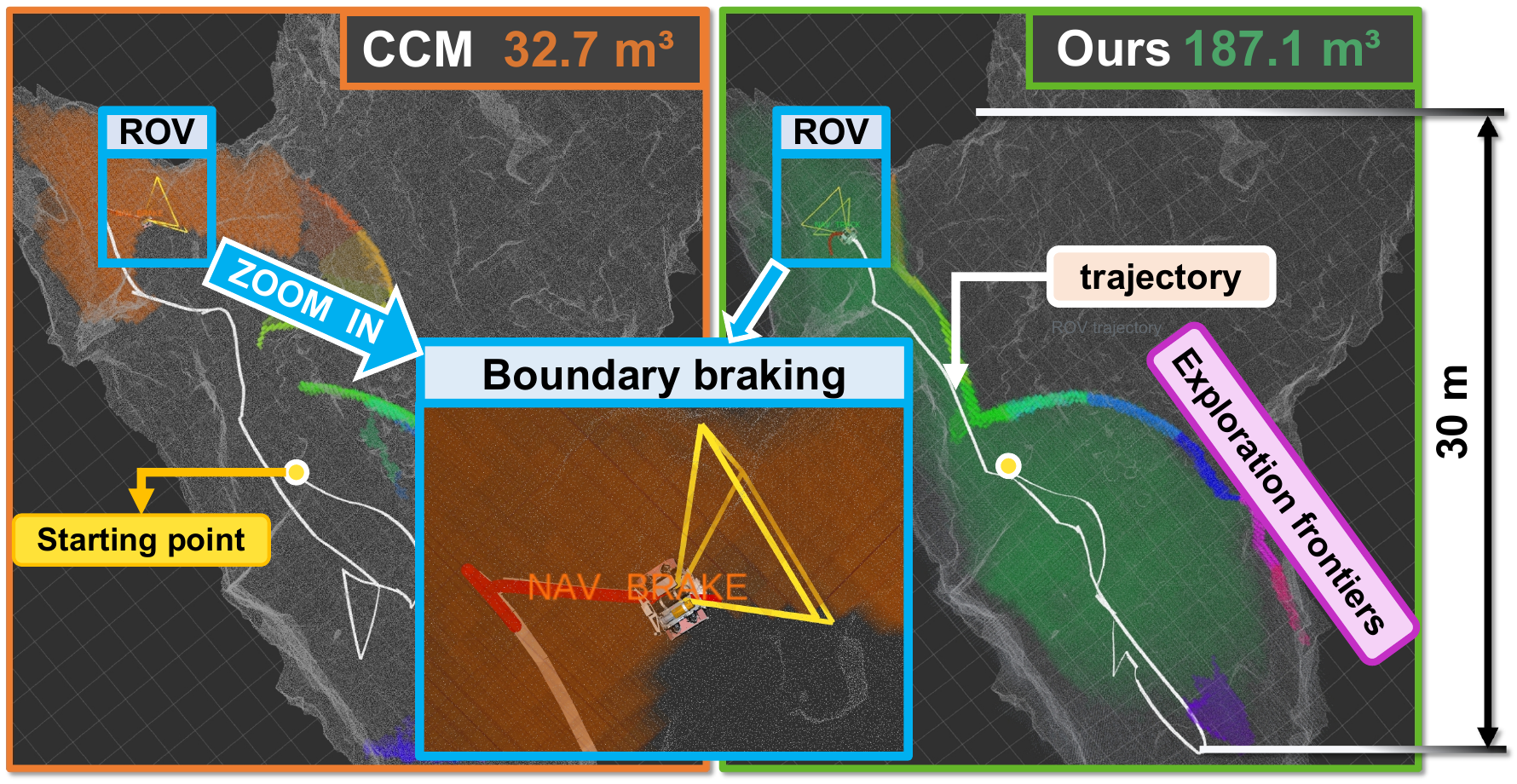}
\caption{Simulated underwater cave exploration using CCM (left) and our method (right). The smaller certified region under CCM (orange) leads to more frequent braking near its boundary.}
\label{fig:cave-exploration}
\vspace{-4pt}
\end{figure}

\subsection{Evaluation on Real Newer College Dataset}
\label{sec:exp-newer}

We further test our method in large-scale outdoor scenes using six trajectory segments from the 2020 Newer College dataset~\cite{ramezani2020newer}
and its 2021 extension~\cite{zhang2021multicamera}. The segments cover
different environments and years, and have an average trajectory length of 300~m.
Stereo images provide visual odometry, and depth is estimated using
Fast-FoundationStereo~\cite{wen2026fastfoundationstereo}. We follow the same experimental setup as used in the Replica experiments.
The longer outdoor trajectories present a greater safety challenge:
Table~\ref{tab:map-results} shows a large nominal map
(12,103.6~m$^3$) with a 54.6\% clearance
overestimation rate. Our method retains 2,411.2~m$^3$ of free space, compared with 688.9~m$^3$ for CCM, with a similar average clearance overestimation rate. In the example in Fig.~\ref{fig:replica-maps} (right),
our positive-field volume increases from 2,292.36 to 3,660.87~m$^3$
after loop closure.

\subsection{Underwater Cave Exploration}
\label{sec:exp-fuel}

We integrate our map into an exploration framework~\cite{zhang2022exploration,zhou2021fuel}
and simulate an ROV in a narrow underwater cave
(Fig.~\ref{fig:certification-illustration}, upper right). To model limited
underwater perception, we set the stereo depth camera's horizontal FOV to $90^\circ$
and its effective range to 5~m. To support safe exploration in confined
spaces, the ROV brakes near the boundary of certified free space and turns its
sensor toward its travel direction to obtain observations before proceeding. We compare navigation using the nominal map, CCM, and our safe distance field.

Fig.~\ref{fig:cave-exploration} shows snapshots from real-time simulation runs. CCM's smaller region leads to repeated boundary approaches and braking, whereas the larger region provided by us requires
fewer such maneuvers. Across runs with random seeds in the
approximately 30~m-long cave, mean exploration time is 192~s with our
map, compared with 178~s for the nominal map and 260~s for CCM. These results suggest that our method can support efficient exploration in confined environments. 
% We are now preparing real ROV experiments with stereo visual-inertial odometry for exploration.

% [VERIFY] Record seeds, number of runs, completion criterion, and collision counts.

%% file: references.bib
@inproceedings{newcombe2011kinectfusion,
  author = {Newcombe, Richard A. and Izadi, Shahram and Hilliges, Otmar and Molyneaux, David and Kim, David and Davison, Andrew J. and Kohli, Pushmeet and Shotton, Jamie and Hodges, Steve and Fitzgibbon, Andrew},
  title = {{KinectFusion}: Real-Time Dense Surface Mapping and Tracking},
  booktitle = {2011 10th IEEE International Symposium on Mixed and Augmented Reality},
  pages = {127--136},
  year = {2011},
  doi = {10.1109/ISMAR.2011.6092378}
}

@article{kaess2012isam2,
  author = {Kaess, Michael and Johannsson, Hordur and Roberts, Richard and
            Ila, Viorela and Leonard, John J. and Dellaert, Frank},
  title = {{iSAM2: Incremental Smoothing and Mapping Using the Bayes Tree}},
  journal = {The International Journal of Robotics Research},
  volume = {31},
  number = {2},
  year = {2012},
  doi = {10.1177/0278364911430419}
}

@book{barfoot2024state,
  author = {Barfoot, Timothy D.},
  title = {State Estimation for Robotics},
  edition = {2},
  publisher = {Cambridge University Press},
  year = {2024},
  doi = {10.1017/9781009299909}
}

@inproceedings{huang2014consistent,
  author = {Huang, Guoquan and Kaess, Michael and Leonard, John J.},
  title = {Towards Consistent Visual-Inertial Navigation},
  booktitle = {IEEE International Conference on Robotics and Automation},
  pages = {4926--4933},
  year = {2014},
  doi = {10.1109/ICRA.2014.6907581}
}

@article{kaess2009covariance,
  author = {Kaess, Michael and Dellaert, Frank},
  title = {{Covariance Recovery from a Square Root Information Matrix for Data Association}},
  journal = {Robotics and Autonomous Systems},
  volume = {57},
  number = {12},
  pages = {1198--1210},
  year = {2009},
  doi = {10.1016/j.robot.2009.06.008}
}

@inproceedings{millane2024nvblox,
  author = {Millane, Alexander and Oleynikova, Helen and Wirbel, Emilie and
            Steiner, Remo and Ramasamy, Vikram and Tingdahl, David and
            Siegwart, Roland},
  title = {{nvblox: GPU-Accelerated Incremental Signed Distance Field Mapping}},
  booktitle = {IEEE International Conference on Robotics and Automation},
  year = {2024}
}

@inproceedings{oleynikova2017voxblox,
  author = {Oleynikova, Helen and Taylor, Zachary and Fehr, Marius and
            Siegwart, Roland and Nieto, Juan},
  title = {{Voxblox: Incremental 3D Euclidean Signed Distance Fields for
            On-Board MAV Planning}},
  booktitle = {IEEE/RSJ International Conference on Intelligent Robots and Systems},
  year = {2017}
}

@inproceedings{florence2018nanomap,
  author = {Florence, Peter R. and Carter, John and Ware, Jake and Tedrake, Russ},
  title = {{NanoMap: Fast, Uncertainty-Aware Proximity Queries with Lazy Search over Local 3D Data}},
  booktitle = {IEEE International Conference on Robotics and Automation},
  year = {2018},
  doi = {10.1109/ICRA.2018.8463195}
}

@misc{zeng2026polytopic,
  author = {Zeng, Guangyang and Gao, Yulong and Shen, Yuan and Chen, Lingpeng
            and Li, Haoying and Shi, Guodong and Wu, Junfeng},
  title = {{Provably Guaranteed Polytopic Uncertainty Quantification for SLAM}},
  year = {2026},
  note = {arXiv:2605.28172v1}
}

@misc{straub2019replica,
  author = {Straub, Julian and others},
  title = {The {Replica} Dataset: A Digital Replica of Indoor Spaces},
  year = {2019},
  note = {arXiv:1906.05797}
}

@inproceedings{ramezani2020newer,
  author = {Ramezani, Milad and Wang, Yiduo and Camurri, Marco and
            Wisth, David and Mattamala, Matias and Fallon, Maurice},
  title = {The {Newer College} Dataset: Handheld {LiDAR}, Inertial and
           Vision with Ground Truth},
  booktitle = {IEEE/RSJ International Conference on Intelligent Robots and Systems},
  year = {2020},
  doi = {10.1109/IROS45743.2020.9340849}
}

@misc{zhang2021multicamera,
  author = {Zhang, Lintong and Camurri, Marco and Wisth, David and Fallon, Maurice},
  title = {Multi-Camera {LiDAR} Inertial Extension to the {Newer College} Dataset},
  year = {2021},
  note = {arXiv:2112.08854}
}

@inproceedings{wen2026fastfoundationstereo,
  author = {Wen, Bowen and Dewan, Shaurya and Birchfield, Stan},
  title = {{Fast-FoundationStereo}: Real-Time Zero-Shot Stereo Matching},
  booktitle = {Proceedings of the IEEE/CVF Conference on Computer Vision and Pattern Recognition},
  pages = {7513--7524},
  year = {2026}
}

@article{zhou2021fuel,
  author = {Zhou, Boyu and Zhang, Yichen and Chen, Xinyi and Shen, Shaojie},
  title = {{FUEL}: Fast {UAV} Exploration Using Incremental Frontier
           Structure and Hierarchical Planning},
  journal = {IEEE Robotics and Automation Letters},
  volume = {6},
  number = {2},
  pages = {779--786},
  year = {2021}
}

@inproceedings{agrawal2025certifiably,
  author = {Agrawal, Devansh R. and Kim, Taekyung and Govindjee, Rajiv and
            Adeshara, Trushant and Yu, Jiangbo and Ravikumar, Anurekha and
            Panagou, Dimitra},
  title = {{Certifiably-Correct Mapping for Safe Navigation Despite Odometry Drift}},
  booktitle = {Proceedings of Robotics: Science and Systems},
  year = {2025}
}

@inproceedings{mourikis2006treatment,
  author = {Mourikis, Anastasios I. and Roumeliotis, Stergios I.},
  title = {On the Treatment of Relative-Pose Measurements for Mobile Robot Localization},
  booktitle = {IEEE International Conference on Robotics and Automation},
  pages = {2277--2284},
  year = {2006},
  doi = {10.1109/ROBOT.2006.1642042}
}

@inproceedings{zhang2022exploration,
  author = {Zhang, Yichen and Zhou, Boyu and Wang, Luqi and Shen, Shaojie},
  title = {Exploration with Global Consistency Using Real-Time Re-integration and Active Loop Closure},
  booktitle = {IEEE International Conference on Robotics and Automation},
  pages = {9682--9688},
  year = {2022},
  doi = {10.1109/ICRA46639.2022.9811892}
}
